\ifdefined\pdfminorversion\pdfminorversion=7\relax\fi
\documentclass[a4paper,fleqn]{cas-dc}
\usepackage[numbers,sort&compress]{natbib}
\usepackage{stix}
\usepackage[ruled]{algorithm2e}

\definecolor{tableAccent}{RGB}{220,0,0}

\AtBeginEnvironment{thebibliography}{\interlinepenalty=10000}

\begin{document}
\let\WriteBookmarks\relax
\let\printorcid\relax
\shorttitle{EvoLog: Tracking Knowledge Evolution}
\shortauthors{Y. Ren et al.}

\title[mode=title]{EvoLog: Tracking Knowledge Evolution with Logs for Retrieval-Augmented Generation}
\author[1]{Yuan Ren}
\fnmark[1]
\ead{renyuan24@mails.ucas.ac.cn}

\author[2]{Gang Zhou}
\fnmark[1]
\ead{zhougang2023@bupt.edu.cn}

\author[1]{Nan Yang}
\ead{nan.yang@ia.ac.cn}

\author[1]{Feifei Li}
\ead{feifei.li@ia.ac.cn}

\author[1]{Mingxue Liao}
\ead{mingxue.liao@ia.ac.cn}

\author[1]{Pin Lv}
\cormark[1]
\ead{pin.lv@ia.ac.cn}

\affiliation[1]{organization={Institute of Automation, Chinese Academy of Sciences},
    city={Beijing},
    country={China}}
\affiliation[2]{organization={School of Artificial Intelligence, Beijing University of Posts and Telecommunications},
    city={Beijing},
    country={China}}

\fntext[1]{These authors contributed equally to this work.}
\cortext[1]{Corresponding author.}

\begin{abstract}
Corpus evolution in retrieval-augmented generation (RAG) systems causes retrievers to return facts that have since changed or become outdated, leading generation models to produce incorrect answers. Existing methods typically address this issue indirectly through index rebuilding, append-only updates, or heuristic downweighting, without explicitly modeling the state transitions in knowledge validity triggered by corpus updates. We argue that outdated knowledge is fundamentally a state-tracking problem. Linking each update to the corresponding existing knowledge and explicitly recording its state transitions in an evolution log allows the retriever to directly identify and exclude invalid information. This reduces reliance on the generation model to distinguish invalid evidence after retrieval. Based on this insight, we propose EvoLog, a log-driven RAG framework for dynamic knowledge bases. EvoLog preserves original documents as direct evidence for retrieval and generation, while evolution logs model the relationships between them as they evolve. It organizes query-specific views of original evidence together with logged evolution information, incorporating knowledge evolution into both retrieval and generation. Experiments on multiple dynamic RAG benchmarks show that EvoLog improves answer quality under outdated-evidence interference and source deletion and restoration, with an F1 gain of 22.43 points over Matched Vanilla on HoH. In addition, EvoLog supports efficient incremental updates by avoiding full index rebuilding.
\end{abstract}


\maketitle
\hypersetup{
    pdfauthor={Yuan Ren, Gang Zhou, Nan Yang, Feifei Li, Mingxue Liao, Pin Lv},
    pdfsubject={},
    pdfcreator={LaTeX}
}

\section{Introduction}
\label{sec:introduction}

Retrieval-augmented generation (RAG) has become a fundamental component of intelligent information systems, providing large language models with factual grounding through external knowledge~\citep{lewis2020rag}. It is therefore widely used in knowledge-intensive applications, including enterprise knowledge management, regulatory compliance review, financial analysis, and customer support. However, real-world knowledge bases undergo continuous updates throughout a system's lifecycle: policies are revised, product version updates make existing functions obsolete, financial reports restate figures, and technical documentation changes as software evolves. As a result, previously indexed statements may lose their validity without any obvious indication while remaining retrievable. The generation model then presents this invalid information to users as evidence-backed content~\citep{ouyang2025hoh}. Corpus evolution thus causes more than a temporary decline in performance: outdated evidence may propagate into system-level decisions and undermine the auditability on which expert systems and decision-support systems rely. Therefore, systematic control over knowledge freshness is essential to the reliability of expert systems that use RAG over continuously evolving knowledge.

\begin{figure}[pos=!t]
    \centering
    \includegraphics[width=\columnwidth]{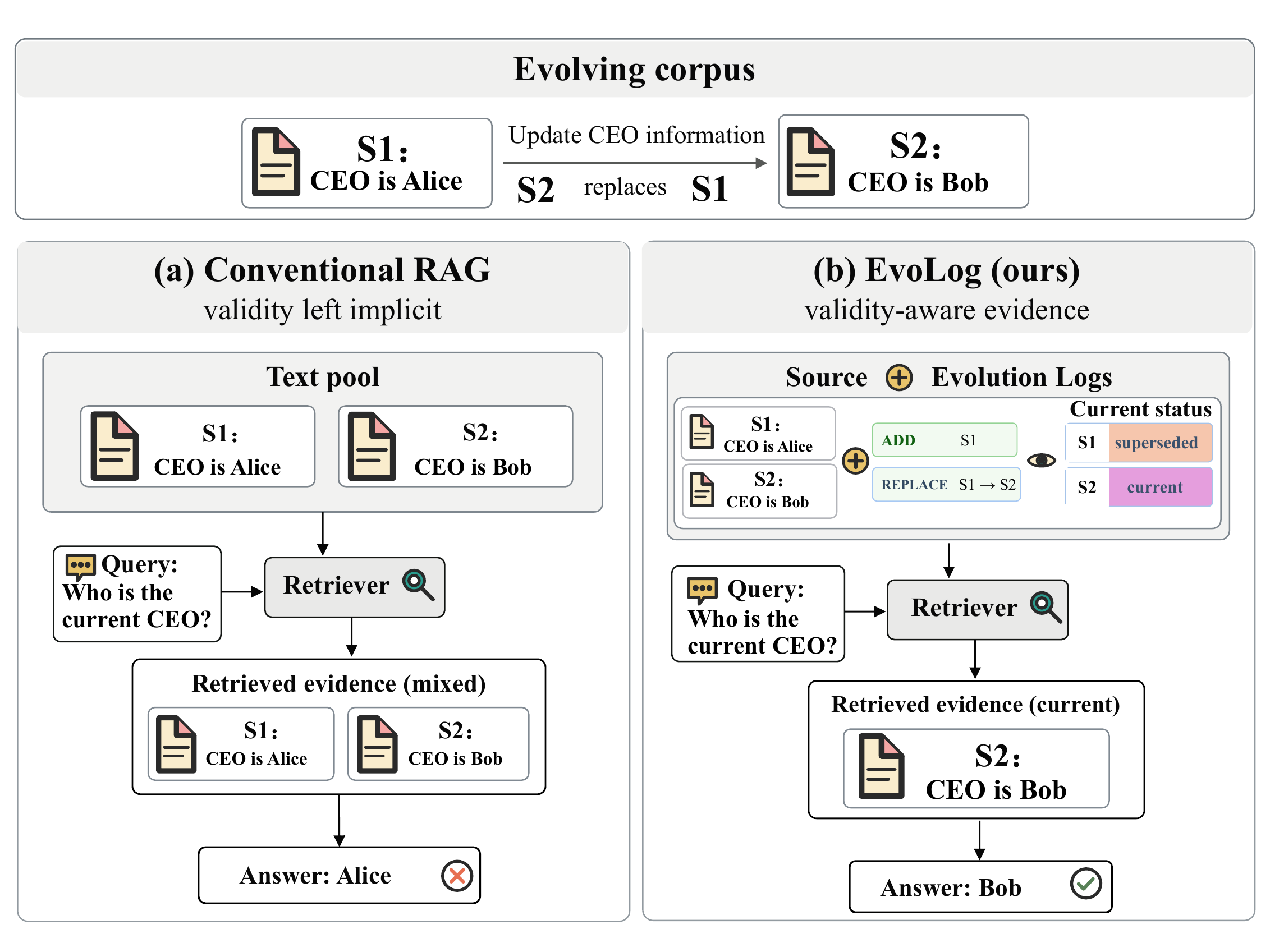}
    \caption{Updating CEO information from Alice ($S_1$) to Bob ($S_2$). (a) Conventional RAG may retrieve both sources and return the outdated answer. (b) EvoLog retains both texts and uses the logged replacement to retrieve $S_2$.}
    \label{fig:motivation}
\end{figure}

Dynamic RAG must not only incorporate new content but also determine which sources still support the current query. The status of the same piece of knowledge can change through revision, deletion, and restoration. A system therefore needs to know not only what is relevant, but also what remains valid at the target time. Existing methods approach knowledge updates from different perspectives. Continual indexing methods, such as AURORA~\citep{aurora}, dynamically adapt retrieval indexes as knowledge changes to avoid costly full rebuilding. Their main focus, however, is improving index-update efficiency rather than explicitly tracking knowledge validity. Temporal- or recency-aware retrieval methods, such as Re$^3$ and TG-RAG~\citep{re3,han2025tgrag}, model recency or temporal structure to suppress outdated evidence and support time-sensitive retrieval. However, knowledge validity is still inferred mainly from temporal signals or graph structure, rather than maintained as an explicit state for each claim. E$^2$RAG organizes retrieval through extracted entities and events, while VersionRAG uses version metadata and change descriptions~\citep{e2rag,huwiler2025versionrag}. Incomplete or inaccurate representations can affect evidence retrieval.

Inspired by the separation of content and state in distributed systems~\citep{raft,juicefs}, EvoLog retains original passages for retrieval and generation and uses operation logs to organize source evolution, without reconstructing document content into entities, relations, or facts. We argue that outdated knowledge is fundamentally a state-tracking problem rather than a problem of text similarity. Evidence selection must therefore account for both semantic relevance and source applicability. Figure~\ref{fig:motivation} illustrates a corpus update reflecting a CEO change from Alice to Bob. Both sources are relevant to the question ``Who is the current CEO?'', but only the replacement source $S_2$ provides current evidence. Retrieving both sources can lead to the outdated answer Alice. EvoLog records the replacement and selects $S_2$ while preserving both original texts.

Specifically, EvoLog retains original source texts, including historical versions, and records source-state changes and relationships in evolution logs. Retrieval selects passages applicable to the query's temporal or version scope, and generation uses their original wording within the input budget. EvoLog reuses unchanged passages and embeddings; maintenance also includes source-state, log, and index operations. This representation explicitly incorporates source validity into retrieval, providing a unified basis for controlling knowledge freshness, restoring historical states, tracing sources, and updating efficiently. EvoLog's core innovation is to extend relevance-driven text retrieval to evidence retrieval constrained by validity, maintain the validity states of knowledge through lightweight evolution logs, and avoid full index rebuilding. Our contributions are summarized as follows:
\begin{enumerate}[(1)]
    \item We identify the disconnect between semantic relevance and evidence validity in dynamic RAG and explain the failure mechanism by which outdated sources are still retrieved and mistakenly used as current evidence.
    \item We propose EvoLog, a log-driven RAG framework that preserves original text while enabling validity-constrained evidence retrieval and evolution-aware generation, and supports incremental maintenance without full index rebuilding.
    \item We conduct systematic evaluations on multiple dynamic RAG benchmarks, demonstrating EvoLog's advantages in tasks involving interference from outdated evidence and version evolution, as well as a favorable trade-off between answer quality and maintenance efficiency.
\end{enumerate}

\section{Related Work}
\label{sec:related_work}

\subsection{Evidence Organization in RAG}

Evidence organization in RAG involves both locating relevant passages and integrating their content. Dense Passage Retrieval (DPR) learns question and passage embeddings for semantic matching~\citep{karpukhin2020dpr}, providing the retrieval component used by RAG~\citep{lewis2020rag}. At the generation stage, Fusion-in-Decoder independently encodes retrieved passages and integrates their representations through decoder attention~\citep{izacard2021fid}. These mechanisms establish passage retrieval and evidence fusion as distinct parts of the pipeline. When supporting information is distributed across passages, structured retrieval provides broader context through aggregation or uses connections to locate evidence. RAPTOR and GraphRAG aggregate evidence by summarizing passage clusters and entity communities, respectively~\citep{sarthi2024raptor,edge2024graphrag}. A complementary use of structure is associative retrieval: HippoRAG propagates query signals through a knowledge graph using Personalized PageRank, and HippoRAG2 strengthens query contextualization by integrating passage nodes and using query-to-triple retrieval with LLM-based relevance filtering~\citep{gutierrez2024hipporag,gutierrez2025hipporag2}. Hierarchical summaries assemble dispersed content, while graph navigation guides access to supporting passages.

The form of the index also determines how much information must be extracted from the corpus. LightRAG indexes entities and relations for dual-level retrieval of specific details and broader topics~\citep{guo2025lightrag}. Explicit relation extraction is not essential to all graph-based designs: LinearRAG connects entities, sentences, and passages while retaining relational semantics in the original text~\citep{zhuang2026linearrag}. These indexing choices are complemented by inference-time evidence assessment. Self-RAG learns when to retrieve and uses reflection tokens to assess passage relevance and response support~\citep{asai2024selfrag}. These advances primarily improve evidence relevance and integration, whereas evolving corpora additionally require explicit management of changes in source applicability.

\begin{figure*}[pos=!t]
    \centering
    \includegraphics[width=\textwidth]{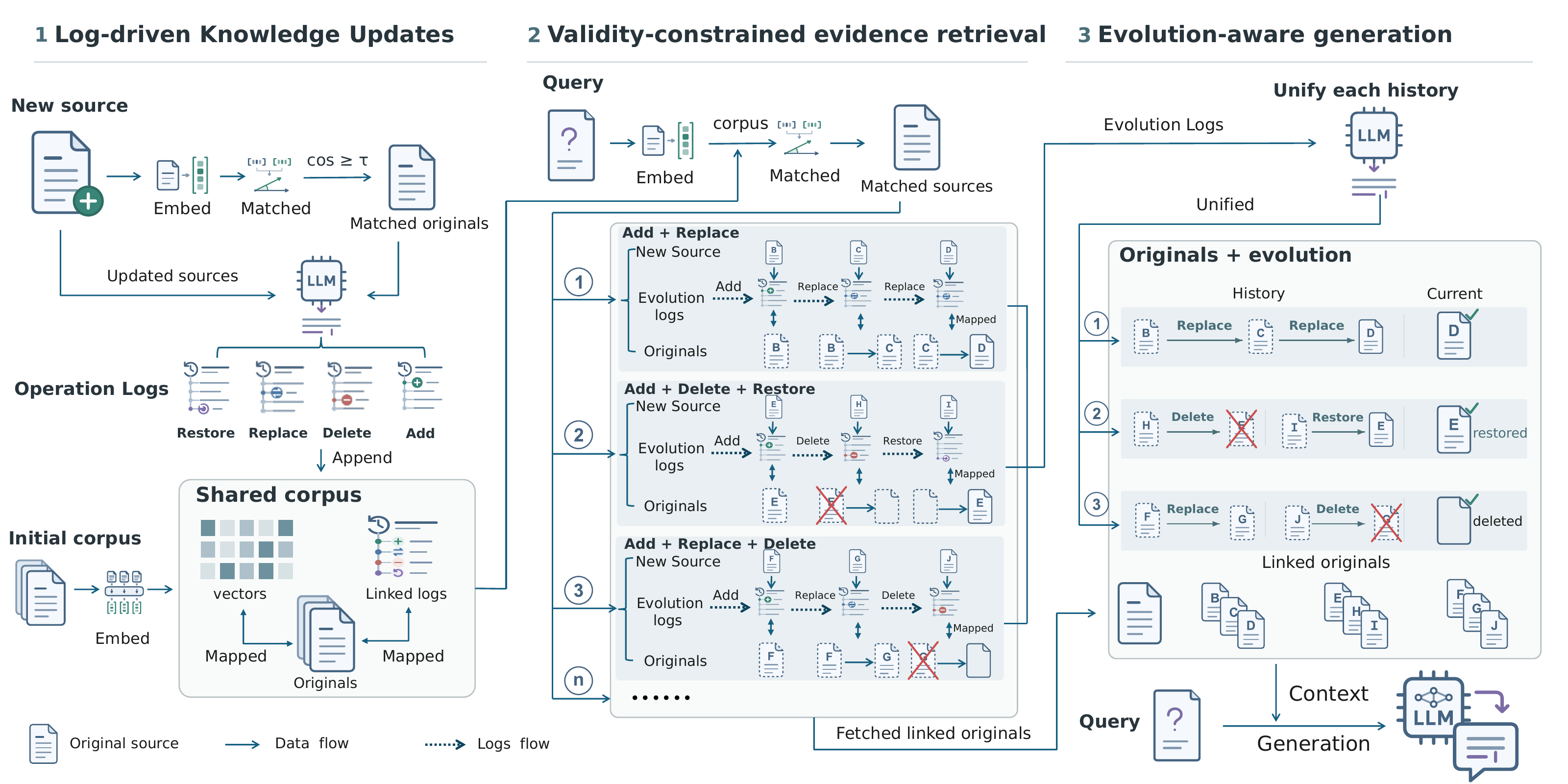}
    \caption{Overview of EvoLog. (1) Original sources are preserved, and additions, replacements, deletions, and restorations are recorded in linked evolution logs. (2) Semantic retrieval, log-guided expansion, and validity filtering select query-appropriate evidence. (3) Selected original passages and consolidated evolution histories are supplied together to the large language model (LLM). Here, $\cos$ denotes cosine similarity, and $\tau$ is the candidate-matching threshold.}
    \label{fig:framework}
\end{figure*}

\subsection{Incremental Maintenance and Knowledge Updates}

As corpora change, evidence organization requires maintenance of indexed items, derived structures, and retrieval representations. FreshDiskANN supports concurrent insertions, deletions, and similarity search in its index~\citep{singh2021freshdiskann}. Structured RAG additionally maintains information derived from documents: LightRAG merges newly extracted entities and relations into its existing graph, while EraRAG uses locality-sensitive hashing to localize structural and summary updates as new chunks arrive~\citep{guo2025lightrag,zhang2025erarag}. Maintaining retrieval quality can also require adapting the representation itself; AURORA adjusts metric representations under distribution shift while retaining the discrete index topology~\citep{aurora}. Updating a representation does not by itself specify how new information changes the status of earlier knowledge. ERASE addresses this issue at the fact level, revising related natural-language facts or marking them false as documents arrive and using timestamped truth-status histories during inference~\citep{li2025erase}. This connects incremental acquisition with consistency management. Distributed systems provide useful precedents for separating stored content from its logical state: Raft derives application state from ordered committed commands~\citep{raft}, and JuiceFS separates immutable stored blocks from metadata that determines the logical file view~\citep{juicefs,juicefs_io}. Maintenance efficiency alone does not determine evidence applicability after updates; EvoLog records source operations separately from original passages, preserving source history while reusing retained embeddings.

\subsection{Temporal and Version-Aware Retrieval}

Temporal and version-aware retrieval makes the query's target context an explicit part of evidence selection. SituatedQA examines answers that depend on temporal or geographical context~\citep{zhang2021situatedqa}; HoH and DRAGOn complement this perspective by evaluating outdated-evidence interference and periodically refreshed corpora, respectively~\citep{ouyang2025hoh,chernogorskii2026dragon}. These settings distinguish changes in the context of a question from changes in the corpus available to answer it. Time can enter retrieval through evidence scoring and filtering or through the structures used to connect evidence. Re$^3$ follows the former route by incorporating temporal signals into semantic matching and using a conflict-aware recency filter to suppress obsolete factual versions~\citep{re3}. Temporal structure can also be encoded in the index: TG-RAG uses timestamped relations and hierarchical time reports~\citep{han2025tgrag}, whereas E$^2$RAG uses entity and event graphs to represent chronological and causal relations in narrative documents~\citep{e2rag}. These mechanisms constrain evidence use according to factual recency, temporal scope, or event relationships.

Document revisions provide another explicit retrieval constraint. VersionRAG links document versions, passages, and changes in a hierarchical graph, combining version-constrained vector search with graph traversal and incrementally adding new versions~\citep{huwiler2025versionrag}. Temporal and version constraints require an explicit account of changing source applicability; EvoLog provides this through operation logs that guide retrieval and generation over original passages without entity or relation extraction.
\section{Proposed Method}
\label{sec:method}

EvoLog preserves original passages as direct evidence and records changes in source states and relationships separately in evolution logs. As shown in Figure~\ref{fig:framework}, the framework comprises three stages. Log-driven knowledge updates record Add, Replace, Delete, and Restore operations, update source states, and reuse unchanged passages and embeddings. Validity-constrained evidence retrieval locates relevant passages semantically, follows source histories through bounded log-guided expansion when needed, and selects original evidence according to query scope and source eligibility. Evolution-aware generation then combines the selected passages with source states, version order, and operation relationships, allowing the generator to distinguish current evidence, historical context, and the recorded basis for change.

Let $\mathcal K_0=\{(s_i,d_i,a_i^0)\}_{i=1}^{n_0}$ denote the initial corpus of $n_0$ source versions, where $s_i$ uniquely identifies a source version, $d_i$ represents its text, and $a_i^0\in\{0,1\}$ indicates its initial active status. Each source text $d_i$ is divided into a set of passages, denoted by $\mathcal P(s_i)$. The initial passage set and active-source set are defined as $\mathcal P_0=\bigcup_{i=1}^{n_0}\mathcal P(s_i)$ and $\mathcal A_0=\{s_i \mid a_i^0=1\}$, respectively. Here, we define $\sigma(p)$ as the function that maps a passage $p$ to its corresponding source version. After $J$ updates, $\mathcal P_J$ retains all passages (including those from inactive historical versions), while $\mathcal L_J$ records the chronological sequence of Add, Replace, Delete, and Restore operations. Crucially, source states are maintained at the version level, whereas retrieval operates at the passage level.

For a given query $q$, semantic relevance is defined as $r_\phi(q,p)=\cos(\phi(q),\phi(p))$, where $\phi$ denotes the text encoder. However, semantic relevance does not equate to evidence validity: a historical passage may remain highly relevant to a query even after its source version becomes inactive. We therefore introduce a query-specific source applicability function $v_q(s)\in\{0,1\}$ to indicate whether a source version $s$ falls within the temporal or version scope of query $q$. Specifically, queries are categorized into three types based on their scopes: (1) \textit{current queries} consider only currently active versions; (2) \textit{historical queries} target versions active at a specified time or version step; and (3) \textit{evolution queries} involve versions active in at least one target state, retaining their corresponding state labels. Given a query $q$, EvoLog aims to select applicable evidence passages $\mathcal E_q$ and combine them with relevant evolution information $g_q$ to construct the generation context, subject to the query scope and input budget. The task is formulated as:
\begin{equation}
\begin{aligned}
\mathcal E_q &\subseteq
\{p\in\mathcal P_J \mid v_q(\sigma(p))=1\},\\
\mathcal C_q &= \operatorname{Combine}(\mathcal E_q,g_q),\\
x_q &= \operatorname{Format}(I,q,\mathcal C_q),\\
\hat y &= \operatorname{LLM}(x_q),\\
|\operatorname{Tok}(x_q)| &\leq T.
\end{aligned}
\label{eq:problem_formulation}
\end{equation}
Here, $I$ denotes the task instructions, $\hat y$ is the generated answer, and $T$ is the input token budget. The original passages provide factual evidence, whereas the evolution information contextualizes the source states and their transitions without altering the underlying evidence applicability. Finally, the generator is instructed to abstain from answering if the applicable evidence is insufficient.

\subsection{Log-Driven Knowledge Updates}
\label{sec:knowledge_updates}

Overwriting a previous document version removes evidence required for historical queries and restoration, whereas retaining versions without their states allows outdated passages to remain candidates for current queries. EvoLog therefore stores each source under a unique identifier and preserves its original passages. Revised text receives a new identifier, while state changes and source relationships are recorded separately.

Let $\ell_j=(j,o_j,S_j^{-},S_j^{+})$ record the order and type of operation $j$, together with disjoint sets of source identifiers to deactivate and activate. Given the ordered log $\mathcal L_{j-1}$ and current active-source set $\mathcal A_{j-1}$, an update is expressed as
\begin{equation}
\begin{aligned}
 \mathcal L_j&=\mathcal L_{j-1}\mathbin{\Vert}[\ell_j],\\
 \mathcal A_j&=(\mathcal A_{j-1}\setminus S_j^{-})\cup S_j^{+}.
\end{aligned}
\label{eq:knowledge_updates}
\end{equation}
Here, $\Vert$ appends records without modifying earlier entries; set difference and union update designated sources while preserving unaffected source states. Add activates a new source; Replace deactivates the previous source and activates its successor; Delete deactivates the designated source; and Restore reactivates a retained, previously deleted source. The operation type distinguishes replacement from deletion even though both remove a source from the current active set. Deleting a successor does not restore its predecessor, and restoration changes only the explicitly designated source. The active-source set supports eligibility checks for current queries, whereas the operation log retains how sources entered or left that set. Different operation sequences can yield the same active set while differing in the sources' addition, restoration, or replacement histories. The log preserves these distinctions for assembling evolution context without altering factual passages.

Source matching in Figure~\ref{fig:framework} uses cosine similarity and threshold $\tau$ to locate potentially related sources. Matching reuses stored embeddings, avoiding the re-encoding of existing passages. Version and semantic links are stored alongside the operation records. Similarity does not establish replacement or validity: state changes follow the supplied operations and affected-source identifiers, as in the shared experimental setting (Section~\ref{sec:experimental_setup}).

Let $\mathcal P_j=\mathcal P_{j-1}\cup\Delta\mathcal P_j$ contain the retained passages after update $j$, where $\Delta\mathcal P_j$ contains new passages requiring encoding. Using the encoder $\phi$, the stored representation is
\begin{equation}
 \mathbf e_j(p)=
 \begin{cases}
  \phi(p), & p\in\Delta\mathcal P_j,\\
  \mathbf e_{j-1}(p), & p\in\mathcal P_{j-1}.
 \end{cases}
 \label{eq:incremental_encoding}
\end{equation}
This separation of content and state changes enables embedding reuse. Add and Replace encode new text, whereas Delete and Restore reuse the retained text and vectors. Retaining original passages also preserves details that summarization or fact extraction may omit. The remaining state, log, and index maintenance costs are included in the measurements in Section~\ref{sec:maintenance_scalability}.

\subsection{Validity-Constrained Evidence Retrieval}
\label{sec:validity_retrieval}

\begingroup
\LinesNumbered
\begin{algorithm}[!t]
    \small
    \DontPrintSemicolon
    \caption{Evidence Retrieval and Generation in EvoLog}
    \label{alg:evolog_query}
    \KwIn{Query $q$; retained passages and vectors; source states and logs $\mathcal L_J$; limits $B,k,d,m$; input budget $T$.}
    \KwOut{Answer $\hat y$ or abstention.}
    Resolve the query scope and $v_q$ from $q$, source metadata, and operation histories\;
    Retrieve $\mathcal D_q$ and select seed sources $\mathcal R_q^{(0)}$\;
    $\mathcal R_q^{+}\leftarrow\varnothing$\;
    \If{evolution scope or $\exists s\in\mathcal R_q^{(0)}:v_q(s)=0$}{
        $\mathcal R_q^{+}\leftarrow\operatorname{Expand}_{d,m}(\mathcal R_q^{(0)};\mathcal L_J,q)$\;
    }
    Merge initially retrieved and log-derived passages within budget $B$\;
    Filter candidates by $v_q$; rerank and select original evidence $\mathcal E_q$\;
    Collect query-relevant records $\mathcal L_q$ from retrieved histories and consolidate them into $g_q$\;
    Preserve $\mathcal E_q$ and fit $g_q$ into the remaining input budget\;
    Assemble the complete request $x_q$ within $T$\;
    Generate $\hat y$ under the query scope and abstention instructions\;
    \Return{$\hat y$}\;
\end{algorithm}
\endgroup

\textbf{Semantic localization.} Query scope follows a fixed priority rule: requests for changes or comparisons between source states use evolution scope; otherwise, a specified evidence time or version selects historical scope, and the default is current scope. Dates that only describe the queried facts do not change the scope. Time and version constraints are mapped to recorded source states using source metadata and operation histories to determine $v_q$. Historical queries change the evidence view without modifying the current corpus state. Algorithm~\ref{alg:evolog_query} summarizes the procedure. From the retained collection $\mathcal P_J$, the semantic retriever returns at most $B$ passages without state prefiltering, and the highest-ranked distinct sources provide up to $k$ seeds:
\begin{equation}
\begin{aligned}
 \mathcal D_q&=\operatorname{Ret}_{B}(q;\mathcal P_J),\\
 \mathcal R_q^{(0)}&=\operatorname{Seed}_{k}(\mathcal D_q).
\end{aligned}
\label{eq:semantic_seeds}
\end{equation}
Cosine similarity supports efficient semantic localization of relevant passages but does not determine version applicability. Seed sources identify relevant evolution histories; their eligibility as evidence is assessed separately. A superseded source can therefore remain useful for navigation without being treated as current evidence.

\textbf{Bounded log-guided expansion.} Expansion is triggered for evolution queries or when a seed is inapplicable under $v_q$. Evolution queries start from all seeds; current and historical queries start only from inapplicable seeds, while applicable seeds remain in $\mathcal D_q$. The operator $\operatorname{Expand}_{d,m}$ follows recorded source links to depth $d$ and returns at most $m$ eligible sources. Let $\mathcal P(\mathcal R)$ denote passages from a source set $\mathcal R$. The combined candidates are
\begin{equation}
\begin{aligned}
 \mathcal R_q^{+}&=
 \begin{cases}
  \operatorname{Expand}_{d,m}(\mathcal R_q^{(0)};\mathcal L_J,q),
     & \text{if needed},\\
  \varnothing, & \text{otherwise},
 \end{cases}\\
 \mathcal D'_q&=\operatorname{Merge}_{B}
       (\mathcal D_q,\mathcal P(\mathcal R_q^{+})).
\end{aligned}
\label{eq:bounded_expansion}
\end{equation}
Traversal follows predecessor and successor links in either direction, prioritizing explicit version and operation links over semantic associations. It can pass through inapplicable sources, but only eligible sources enter $\mathcal R_q^{+}$. Thus, if the initial results for a current query are all inactive, their seeds are used to seek active successors within the expansion limits. No additional global retrieval is performed. $\operatorname{Merge}_{B}$ deduplicates passages and reserves part of the shared budget for log-derived candidates, retaining initially retrieved candidates to preserve access beyond the seed histories. When expansion is not triggered, $\mathcal D'_q=\mathcal D_q$.

\textbf{Source eligibility and passage selection.} EvoLog filters the merged candidates by source applicability before reranking and selecting original evidence:
\begin{equation}
\begin{aligned}
 \mathcal V_q&=\{p\in\mathcal D'_q:v_q(\sigma(p))=1\},\\
 \mathcal E_q&=\operatorname{Select}_{T}
       \bigl(\operatorname{Rerank}(q,\mathcal V_q)\bigr).
\end{aligned}
\label{eq:valid_sources}
\end{equation}
This explicit filter separates relevance from applicability. Semantic similarity does not override a source's recorded ineligibility for the requested state. Conversely, a superseded passage may remain applicable to a historical query. Retained passages carry source identifiers, versions, and state labels to distinguish historical evidence from current evidence. Source links identify related histories whose passages may differ in relevance to the query. Reranking prioritizes question-relevant passages after the validity constraint is applied. Selection retains their original text within budget $T$, after reserving space for the question, instructions, and required source labels. Expansion supplies additional candidates, filtering controls eligibility, and reranking controls passage relevance.

\begingroup
\makeatletter
\def\@dbflt#1{\@xdblfloat{#1}[t]}
\makeatother
\begin{table*}[pos=t]
\centering
\caption{Evaluation configuration. Each instance pairs one original question with one evaluation sequence (seq.).\\ Answerable and Unanswerable report checkpoint counts; percentages are relative to all checkpoints in each dataset--group pair.}
\label{tab:benchmark_tracks}
\fontsize{9.5}{11.5}\selectfont
\setlength{\tabcolsep}{4pt}
\renewcommand{\arraystretch}{1.13}
\begin{tabular*}{\textwidth}{@{\extracolsep{\fill}}ll*{5}{c}@{}}
\toprule
\multirow{2}{*}{Dataset}
 & \multirow{2}{*}{Group}
 & \multicolumn{2}{c}{\textbf{Evaluation instances}}
 & \multicolumn{3}{c}{\textbf{Checkpoints}} \\
\cmidrule(lr){3-4}\cmidrule(lr){5-7}
 & & Questions & Seq./question & Per seq. & Answerable & Unanswerable \\
\midrule
\textbf{HoH}~\citep{ouyang2025hoh}
 & Stale & 1,000 & 1 & 1 & 1,000 (100\%) & 0 (0\%) \\
\addlinespace[3pt]
\multirow{3}{*}{\textbf{VersionQA}~\citep{huwiler2025versionrag}}
 & Update & 100 & 10 & 2 & 1,800 (90\%) & 200 (10\%) \\
 & Delete & 100 & 10 & 2 & 1,400 (70\%) & 600 (30\%) \\
 & Restore & 100 & 10 & 3 & 2,400 (80\%) & 600 (20\%) \\
\addlinespace[3pt]
\multirow{3}{*}{\textbf{ECT-QA}~\citep{han2025tgrag}}
 & Add & 300 & 1 & 2 & 450 (75\%) & 150 (25\%) \\
 & Delete & 300 & 1 & 2 & 420 (70\%) & 180 (30\%) \\
 & Restore & 300 & 1 & 3 & 720 (80\%) & 180 (20\%) \\
\addlinespace[3pt]
\multirow{2}{*}{\textbf{DRAGOn}~\citep{chernogorskii2026dragon}}
 & Add & 200 & 1 & 2 & 300 (75\%) & 100 (25\%) \\
 & Control & 200 & 1 & 2 & 400 (100\%) & 0 (0\%) \\
\bottomrule
\end{tabular*}
\end{table*}
\endgroup

\subsection{Evolution-Aware Generation}
\label{sec:evolution_generation}

Original passages alone may not convey replacement relationships between versions or the restoration of a previously deleted source. EvoLog therefore supplies the associated evolution history alongside the original evidence. Let $\mathcal L_q$ contain relevant records from the retrieved source histories, including state changes that explain a source's exclusion. The generation context is
\begin{equation}
\begin{aligned}
 g_q&=\operatorname{Consolidate}(\mathcal L_q),\\
 \mathcal C_q&=\operatorname{Assemble}(\mathcal E_q,g_q).
\end{aligned}
\label{eq:context_pack}
\end{equation}
$\operatorname{Consolidate}$ organizes related records by source and operation order, preserving identifiers, state changes, and version links within the requested temporal or version scope. $\operatorname{Assemble}$ associates this history with the selected original passages while preserving their text. Passages support the answer's factual content; logs specify source applicability and recorded changes. Explicit operation records reduce the need for the generator to infer replacement, deletion, or restoration from textual similarity alone.

The CEO transition in Figure~\ref{fig:motivation} can be represented by two revisions of a company's leadership page: $S_1$ identifies Alice as CEO, whereas $S_2$ identifies Bob. A supplied Replace operation deactivates $S_1$ and activates $S_2$, while both original texts remain stored. For ``Who is the current CEO?'', only $S_2$ is eligible; ``Who was listed as CEO in the previous version?'' can use $S_1$ as historical evidence. An evolution query such as ``How did the CEO information change between these revisions?'' can use both sources under their respective state labels. If semantic retrieval locates only one revision, bounded log-guided expansion can follow the replacement link to obtain additional candidates for this comparison. The selected original passages then enter the generation context with the replacement record. Their original wording provides the factual evidence, while the log specifies how the sources relate to the requested states. The same retained texts thus support distinct evidence views according to the query's temporal or version scope.

The generator processes the assembled input $x_q$. The budget in Eq.~\eqref{eq:problem_formulation} covers the entire input, including original passages, operation context, identifiers, labels, and instructions. Original evidence is selected first; operation descriptions use the remaining space and are shortened when necessary, without replacing passages with summaries or extracted facts. The generator is instructed to distinguish current evidence, historical background, and the recorded basis for change, and to abstain when admissible evidence is insufficient.
\section{Experiments}
\label{sec:experiments}

We evaluate EvoLog on four dynamic RAG benchmarks, measuring answer quality, evidence validity, maintenance cost, and query latency. State-filtering controls and component ablations assess validity filtering, log-guided expansion, and evolution context; representation comparisons assess the use of original passages. We also measure the effect of answer reuse on generation cost and answer quality.

\subsection{Experimental Setup}
\label{sec:experimental_setup}

\textbf{Datasets and sampling.} Table~\ref{tab:benchmark_tracks} summarizes the evaluation configuration and checkpoint counts. The benchmarks cover time-sensitive Wikipedia facts (HoH), versioned technical documentation (VersionQA), earnings-call transcripts (ECT-QA), and news (DRAGOn). Sampling is stratified by month for HoH and by company and year for the specific-question subset of ECT-QA. Each DRAGOn group includes 50 questions of each type: simple, set, multi-hop, and conditional. VersionQA retains all 100 original questions. For VersionQA and ECT-QA, the same questions are used across groups within each dataset; DRAGOn uses disjoint Add and Control question sets.

\textbf{Evaluation sequences.} An instance pairs one original question with a sequence comprising an initial corpus snapshot and zero or more specified operations. A checkpoint is a state at which that question is evaluated. VersionQA uses ten distinct sequences for each question in each group to cover different valid source states, varying the initial snapshot, affected sources, or valid operation order. Sequence construction uses existing sources, documented version relations, and executable operations. We sample sequences with a fixed random seed under the answerability quotas reported in Table~\ref{tab:benchmark_tracks}.

\begingroup
\makeatletter
\def\@dbflt#1{\@xdblfloat{#1}[t]}
\makeatother
\begin{table*}[pos=t]
\centering
\definecolor{EvoPositive}{HTML}{2F7D48}
\definecolor{EvoNegative}{HTML}{B52E45}
\caption{F1 and DTA on HoH and VersionQA. Boldface and underlining denote the best overall and baseline scores, respectively.\\ $\Delta$ = EvoLog $-$ best baseline; percentages in parentheses are relative differences from that baseline.}
\label{tab:main_results}
\small
\setlength{\tabcolsep}{4pt}
\renewcommand{\arraystretch}{1.13}
\begin{tabular*}{\textwidth}{@{\extracolsep{\fill}}l*{7}{c}@{}}
\toprule
\multirow{3}{*}{Method} & \textbf{HoH} & \multicolumn{6}{c}{\textbf{VersionQA}} \\
\cmidrule(lr){2-2}\cmidrule(lr){3-8}
& Stale & \multicolumn{2}{c}{Update} & \multicolumn{2}{c}{Delete} & \multicolumn{2}{c}{Restore} \\
\cmidrule(lr){3-4}\cmidrule(lr){5-6}\cmidrule(lr){7-8}
& F1 $\uparrow$ & F1 $\uparrow$ & DTA (\%) $\uparrow$ & F1 $\uparrow$ & DTA (\%) $\uparrow$ & F1 $\uparrow$ & DTA (\%) $\uparrow$ \\
\midrule
\multicolumn{8}{c}{\textbf{\textit{Vector Retrieval}}} \\[1pt]
Matched Vanilla & 52.70 & 43.80 & 32.8 & 68.90 & 53.6 & 57.30 & 36.7 \\
Naive-RAG & 50.54 & 41.36 & 29.4 & 65.84 & 49.8 & 49.62 & 29.6 \\
\addlinespace[2pt]
\multicolumn{8}{c}{\textbf{\textit{Question Decomposition}}} \\[1pt]
QD-RAG & 53.08 & 44.21 & 33.6 & 69.16 & 54.0 & 57.66 & 37.2 \\
\addlinespace[2pt]
\multicolumn{8}{c}{\textbf{\textit{Graph Retrieval}}} \\[1pt]
TG-RAG & 61.42 & 45.17 & 34.1 & 70.48 & 55.2 & 55.24 & 35.0 \\
GraphRAG & 55.36 & 45.63 & 34.8 & 61.87 & 44.6 & 58.31 & 39.5 \\
LightRAG & 56.04 & 44.36 & 33.1 & 69.72 & 53.7 & 53.88 & 33.0 \\
HippoRAG2 & 55.72 & 44.81 & 33.5 & 70.13 & 54.3 & 54.97 & 34.2 \\
LinearRAG & 54.86 & 47.64 & 36.4 & 74.36 & 61.0 & 52.46 & 32.4 \\
\addlinespace[2pt]
\multicolumn{8}{c}{\textbf{\textit{Hierarchical Retrieval}}} \\[1pt]
RAPTOR & 54.31 & 43.96 & 31.9 & 62.57 & 45.0 & 45.18 & 25.1 \\
\addlinespace[2pt]
\multicolumn{8}{c}{\textbf{\textit{Version-aware Retrieval}}} \\[1pt]
VersionRAG & \underline{70.46} & \underline{\textbf{49.06}} & \underline{\textbf{39.2}} & \underline{74.92} & \underline{62.7} & \underline{61.08} & \underline{43.6} \\
\addlinespace[2pt]
\multicolumn{8}{c}{\textbf{\textit{Source Evolution Logs}}} \\[1pt]
\textbf{EvoLog} & \textbf{75.13} & 48.50 & 38.6 & \textbf{76.80} & \textbf{65.4} & \textbf{66.40} & \textbf{51.8} \\
\midrule
$\Delta$ vs. best & \shortstack[c]{\textcolor{EvoPositive}{$+4.67$} \\ {\scriptsize\textcolor{EvoPositive}{$(+6.63\%)$}}} & \shortstack[c]{\textcolor{EvoNegative}{$-0.56$} \\ {\scriptsize\textcolor{EvoNegative}{$(-1.14\%)$}}} & \shortstack[c]{\textcolor{EvoNegative}{$-0.6$} \\ {\scriptsize\textcolor{EvoNegative}{$(-1.53\%)$}}} & \shortstack[c]{\textcolor{EvoPositive}{$+1.88$} \\ {\scriptsize\textcolor{EvoPositive}{$(+2.51\%)$}}} & \shortstack[c]{\textcolor{EvoPositive}{$+2.7$} \\ {\scriptsize\textcolor{EvoPositive}{$(+4.31\%)$}}} & \shortstack[c]{\textcolor{EvoPositive}{$+5.32$} \\ {\scriptsize\textcolor{EvoPositive}{$(+8.71\%)$}}} & \shortstack[c]{\textcolor{EvoPositive}{$+8.2$} \\ {\scriptsize\textcolor{EvoPositive}{$(+18.81\%)$}}} \\
\bottomrule
\end{tabular*}
\end{table*}
\endgroup

\textbf{Operations and checkpoints.} Stale uses one current-state checkpoint with outdated sources present. Add and Delete are evaluated before and after the operation; Update is evaluated before and after a documented version transition under the operation semantics in Section~\ref{sec:knowledge_updates}. Restore evaluates states before deletion, after deletion, and after reactivating the same source version. Delete and Restore sequences are constructed separately. Add and Control share insertion events and checkpoints; Control answers and required evidence remain unchanged. New sources are unavailable before insertion. Evidence eligibility follows the query scope in Section~\ref{sec:method}: current questions use the checkpoint state, whereas historical and evolution questions retain their requested times or versions. Answerability is determined from all applicable evidence. Add's final checkpoint, Delete's initial checkpoint, and Restore's first and final checkpoints are answerable; Update has at least one answerable checkpoint. After deletion, abstention is required only when the remaining applicable evidence is insufficient.

\textbf{Compared methods.} Baseline selection emphasizes evidence organization and source-state maintenance under explicitly specified operations. Re$^3$ addresses temporal matching and recency-based conflict filtering~\citep{re3}, whereas ERASE infers fact-level revisions from incoming documents~\citep{li2025erase}. We group the evaluated methods into six categories according to their primary retrieval or evidence organization mechanism: vector retrieval, question decomposition, graph retrieval, hierarchical retrieval, version-aware retrieval, and source evolution logs (Tables~\ref{tab:main_results} and~\ref{tab:retention_results}). The baselines are Matched Vanilla, Naive-RAG, QD-RAG, TG-RAG~\citep{han2025tgrag}, GraphRAG~\citep{edge2024graphrag}, LightRAG~\citep{guo2025lightrag}, HippoRAG2~\citep{gutierrez2025hipporag2}, LinearRAG~\citep{zhuang2026linearrag}, RAPTOR~\citep{sarthi2024raptor}, and VersionRAG~\citep{huwiler2025versionrag}. VersionRAG serves as the version-aware baseline. For the mechanism analysis, we additionally introduce State-filtered Vanilla, which augments Matched Vanilla with filtering for the target source state and uses the same deletion and restoration semantics as EvoLog. It neither expands evidence with log-linked original text nor provides evolution context to the generator. This control assesses the combined contribution of log-guided expansion and evolution context beyond basic state filtering.

\textbf{Shared configuration.} All methods have access to the same original texts, historical versions, operation records, and affected-source identifiers available at each checkpoint. Within each evaluation group, the instances, checkpoints, generator Qwen3.5-27B~\citep{qwen35_27b}, input length limit, and output requirements are identical across methods. The generator runs in BF16 on a single NVIDIA A800 80GB GPU. Matched Vanilla, State-filtered Vanilla, and EvoLog additionally share bge-m3~\citep{bgem3} and bge-reranker-v2-m3~\citep{bgereranker}; the other methods retain their respective retrieval pipelines. Naive-RAG retains its separate retrieval configuration and is reported separately from Matched Vanilla. Table~\ref{tab:implementation_settings} gives the experimental values of EvoLog's parameters defined in Section~\ref{sec:method}. EvoLog uses 512-token passages with 64-token overlap. When expansion is triggered, 40 candidate slots are reserved for initial retrieval and 24 for log-derived passages; unused slots are reassigned after deduplication. Answer caching is disabled in the main experiments, mechanism analyses, and ablation studies; serving-level prefix caching is disabled throughout.

\begin{table}[pos=t]
\centering
\caption{EvoLog parameter settings.}
\label{tab:implementation_settings}
\fontsize{9.5}{11.5}\selectfont
\setlength{\tabcolsep}{4pt}
\renewcommand{\arraystretch}{1.15}
\begin{tabular*}{\columnwidth}{@{\extracolsep{\fill}}lcr@{}}
\toprule
\textbf{Parameter} & \textbf{Symbol} & \textbf{Value} \\
\midrule
Source-matching threshold & $\tau$ & 0.80 \\
\addlinespace[2pt]
Candidate passages & $B$ & 64 \\
Expansion seed sources & $k$ & 4 \\
Expansion depth & $d$ & 3 \\
Eligible expansion sources & $m$ & 8 \\
\addlinespace[2pt]
Input budget & $T$ & 4,096 tokens \\
\bottomrule
\end{tabular*}
\end{table}

\begingroup
\makeatletter
\def\@dbflt#1{\@xdblfloat{#1}[t]}
\makeatother
\begin{table*}[pos=t]
\centering
\definecolor{EvoPositive}{HTML}{2F7D48}
\definecolor{EvoNegative}{HTML}{B52E45}
\caption{F1 on ECT-QA and DRAGOn. Boldface and underlining denote the best overall and baseline scores, respectively.\\ $\Delta$ = EvoLog $-$ best baseline; percentages in parentheses are relative differences from that baseline.}
\label{tab:retention_results}
\small
\setlength{\tabcolsep}{4pt}
\renewcommand{\arraystretch}{1.13}
\begin{tabular*}{\textwidth}{@{\extracolsep{\fill}}l*{5}{c}@{}}
\toprule
\multirow{2}{*}{Method} & \multicolumn{3}{c}{\textbf{ECT-QA}} & \multicolumn{2}{c}{\textbf{DRAGOn}} \\
\cmidrule(lr){2-4}\cmidrule(lr){5-6}
& Add $\uparrow$ & Delete $\uparrow$ & Restore $\uparrow$ & Add $\uparrow$ & Control $\uparrow$ \\
\midrule
\multicolumn{6}{c}{\textbf{\textit{Vector Retrieval}}} \\[1pt]
Matched Vanilla & 50.59 & 43.43 & 37.93 & 63.00 & 28.70 \\
Naive-RAG & 62.17 & 42.30 & 38.01 & 62.23 & 28.09 \\
\addlinespace[2pt]
\multicolumn{6}{c}{\textbf{\textit{Question Decomposition}}} \\[1pt]
QD-RAG & 51.12 & 43.71 & 37.62 & 63.18 & 28.52 \\
\addlinespace[2pt]
\multicolumn{6}{c}{\textbf{\textit{Graph Retrieval}}} \\[1pt]
TG-RAG & 51.53 & 44.06 & 37.74 & 60.84 & 26.18 \\
GraphRAG & 48.61 & 42.93 & 37.86 & \underline{\textbf{64.75}} & 25.52 \\
LightRAG & \underline{63.45} & 42.68 & 39.16 & 62.14 & 29.73 \\
HippoRAG2 & 44.22 & 43.18 & 38.09 & 64.70 & \underline{\textbf{29.97}} \\
LinearRAG & 46.38 & 44.24 & 37.88 & 62.86 & 28.07 \\
\addlinespace[2pt]
\multicolumn{6}{c}{\textbf{\textit{Hierarchical Retrieval}}} \\[1pt]
RAPTOR & 47.89 & 40.14 & 35.22 & 61.16 & 28.39 \\
\addlinespace[2pt]
\multicolumn{6}{c}{\textbf{\textit{Version-aware Retrieval}}} \\[1pt]
VersionRAG & 60.28 & \underline{44.58} & \underline{40.42} & 63.14 & 28.82 \\
\addlinespace[2pt]
\multicolumn{6}{c}{\textbf{\textit{Source Evolution Logs}}} \\[1pt]
\textbf{EvoLog} & \textbf{63.92} & \textbf{44.76} & \textbf{40.86} & 63.09 & 28.88 \\
\midrule
$\Delta$ vs. best & \shortstack[c]{\textcolor{EvoPositive}{$+0.47$} \\ {\scriptsize\textcolor{EvoPositive}{$(+0.74\%)$}}} & \shortstack[c]{\textcolor{EvoPositive}{$+0.18$} \\ {\scriptsize\textcolor{EvoPositive}{$(+0.40\%)$}}} & \shortstack[c]{\textcolor{EvoPositive}{$+0.44$} \\ {\scriptsize\textcolor{EvoPositive}{$(+1.09\%)$}}} & \shortstack[c]{\textcolor{EvoNegative}{$-1.66$} \\ {\scriptsize\textcolor{EvoNegative}{$(-2.56\%)$}}} & \shortstack[c]{\textcolor{EvoNegative}{$-1.09$} \\ {\scriptsize\textcolor{EvoNegative}{$(-3.64\%)$}}} \\
\bottomrule
\end{tabular*}
\end{table*}
\endgroup

\textbf{Answer quality and dynamic consistency.} Token-level F1 measures overlap between generated and reference answers; exact match (EM) requires equality after normalization. Within each group, F1 and EM are averaged over checkpoints within each sequence, then over sequences for each original question, and finally across original questions. DTA assigns one to an instance only if source-state correctness, required evidence coverage, valid evidence use, and exact answer matching hold at every checkpoint, and zero otherwise. These binary scores are averaged over sequences for each original question and then across original questions. At unanswerable checkpoints, a correct standardized abstention receives full credit for F1 and EM. All methods use the same source-state annotations. F1 is reported on a 0--100 scale; EM and DTA are percentages.

\textbf{Evidence quality.} CER@5 measures the recall of required current sources in the top five evidence items. SEE@5 measures the proportion of checkpoints at which these items contain at least one stale source that is invalid for the target state. Both metrics are computed after filtering and expansion, using the top five items after deduplication by version-specific source identifier; all available items are used when fewer than five remain. Source coverage on Restore measures the coverage of required sources in the final generation input, including historical sources needed to answer the question. CER@5 and source coverage include only checkpoints with nonempty reference source sets; SEE@5 includes all checkpoints. For each metric, eligible checkpoint scores are averaged within each sequence, then over eligible sequences for each original question, and finally across eligible original questions. All three metrics are reported as percentages.

\begingroup
\makeatletter
\def\@dbflt#1{\@xdblfloat{#1}[t]}
\makeatother
\begin{figure*}[pos=t]
    \centering
    \includegraphics[width=\textwidth]{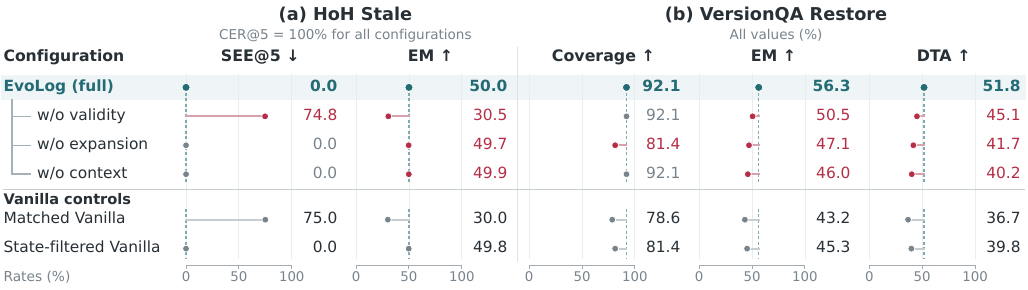}
    \caption{Component ablations of EvoLog with Matched Vanilla and State-filtered Vanilla as controls. Each w/o variant removes one component. Dashed lines indicate full EvoLog scores; red and gray indicate degraded and unchanged performance relative to full EvoLog, respectively, for the ablation variants. All values are percentages.}
    \label{fig:mechanism}
\end{figure*}
\endgroup

\begin{figure}[pos=t]
    \centering
    \includegraphics[width=\columnwidth]{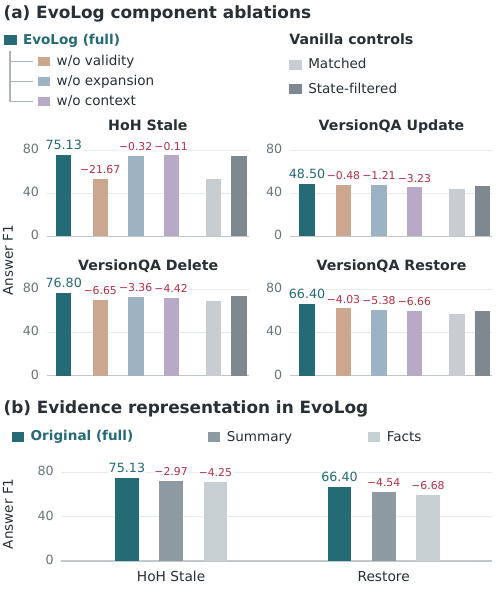}
    \caption{EvoLog ablations and evidence representations. (a) Each w/o variant removes one component from EvoLog; Matched Vanilla and State-filtered Vanilla serve as controls. (b) Original denotes full EvoLog; Summary and Facts use source summaries and extracted facts, respectively. Bars represent F1; red labels report variant F1 minus full EvoLog F1.}
    \label{fig:ablations}
\end{figure}

\subsection{Main Results on Dynamic Question Answering}
\label{sec:main_results}

\textbf{Interference from stale evidence.} HoH includes older sources that are semantically relevant to current questions but are no longer valid, providing a direct test of answer quality under interference from stale evidence. EvoLog achieves an F1 of 75.13, exceeding Matched Vanilla under the same base configuration by 22.43 points and the strongest external baseline, VersionRAG, by 4.67 points (Table~\ref{tab:main_results}).

\textbf{Source-state changes.} On the Delete and Restore groups of VersionQA, EvoLog achieves F1 scores of 76.80 and 66.40, respectively, exceeding VersionRAG by 1.88 and 5.32 points. The corresponding DTA gains are 2.7 and 8.2 percentage points. The joint F1 and DTA improvements indicate more accurate answers and better consistency with source states across deletion and restoration checkpoints. On Update, EvoLog performs comparably to VersionRAG: its F1 of 48.50 and DTA of 38.6\% are lower by 0.56 points and 0.6 percentage points, respectively. Version-specific question answering also requires locating relevant evidence within the specified version, whereas source-state management addresses only the validity constraint. EvoLog's main advantage on this benchmark therefore lies in maintaining state consistency during deletion and restoration.

\textbf{Other dynamic settings.} ECT-QA combines corpus changes, integration of financial evidence, and subsequent reasoning. EvoLog achieves F1 scores of 63.92, 44.76, and 40.86 on Add, Delete, and Restore, respectively, exceeding the strongest external baseline in each group by 0.47, 0.18, and 0.44 points (Table~\ref{tab:retention_results}). EvoLog thus achieves modest gains in all three groups. Source-state management addresses evidence validity, while the integration of financial evidence and the associated reasoning remain dependent on downstream retrieval and generation.

\textbf{New content and unaffected questions.} On DRAGOn, EvoLog achieves an Add F1 of 63.09, close to Matched Vanilla's 63.00 and below GraphRAG's 64.75. Its Control F1 is 28.88, close to Matched Vanilla's 28.70 and below HippoRAG2's 29.97. Add does not directly deactivate existing sources, and Control leaves the reference answers and required valid sources unchanged; these two groups place less demand on tracking changes in source validity. EvoLog maintains overall answer quality comparable to the matched vector retrieval baseline in these settings. Its main benefits are concentrated in tasks that require excluding invalid evidence or tracking source-state changes.

\subsection{Mechanism Analysis and Ablation Studies}
\label{sec:ablations}

We use component ablations and state-filtering controls to assess validity filtering, log-guided expansion, and evolution context. We also compare original passages with summaries and extracted facts. State-filtered Vanilla has the same deletion and restoration capabilities as EvoLog. Differences between this control and full EvoLog therefore reflect the benefits of evolution-aware processing beyond basic state maintenance.

\textbf{Evidence validity.} Fig.~\ref{fig:mechanism}(a) identifies validity filtering as the main source of EvoLog's HoH EM gain. CER@5 is 100\% for every configuration, yet removing validity filtering raises SEE@5 from zero to 74.8\% and lowers EM from 50.0\% to 30.5\%, a loss of 19.5 percentage points. Removing expansion or context preserves zero SEE@5, with EM lower by 0.3 or 0.1 points, respectively. The separate Vanilla controls corroborate this mechanism: state filtering reduces SEE@5 from 75.0\% to zero and raises EM from 30.0\% to 49.8\%.

\textbf{Evolution information.} Fig.~\ref{fig:mechanism}(b) shows that full EvoLog achieves the highest EM (56.3\%) and DTA (51.8\%) on VersionQA Restore. Removing validity filtering retains 92.1\% coverage but reduces EM and DTA by 5.8 and 6.7 percentage points. Removing expansion lowers coverage by 10.7 points to 81.4\%, with EM and DTA losses of 9.2 and 10.1 points. Removing context preserves 92.1\% coverage with original-text identifiers, ordering, and content fixed, yet EM and DTA fall by 10.3 and 11.6 points. Expansion therefore improves required-source coverage, while context improves answer quality with the same original texts.

\begingroup
\makeatletter
\def\@dbflt#1{\@xdblfloat{#1}[t]}
\makeatother
\begin{figure*}[pos=t]
    \centering
    \includegraphics[width=\textwidth]{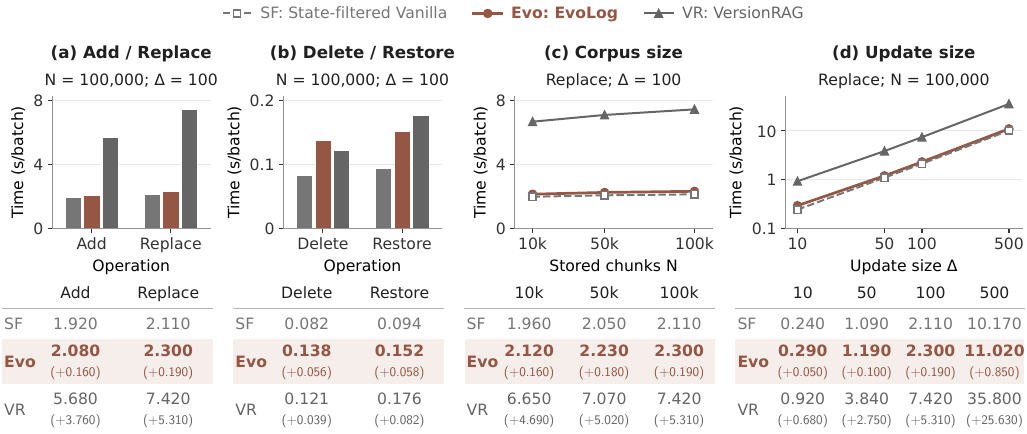}
    \caption{Incremental maintenance cost. (a--b) $N=100{,}000$, $\Delta=100$. (c) Replace, $\Delta=100$. (d) Replace, $N=100{,}000$; both axes are logarithmic. Times (s/batch) are medians over 30 paired batches; $N$ includes historical chunks. Parenthesized values are differences from the State-filtered Vanilla median under the same operation and scale settings.}
    \label{fig:maintenance}
\end{figure*}
\endgroup

\begin{figure}[pos=t]
    \centering
    \includegraphics[width=\columnwidth]{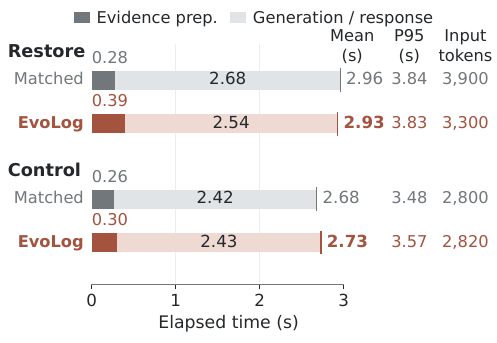}
    \caption{Online latency on VersionQA Restore and DRAGOn Control with answer caching disabled. Dark and light segments represent mean evidence-preparation and generation/response times (s), respectively. Mean and P95 denote the mean and 95th percentile of end-to-end latency (s); Input tokens reports mean final-generation input tokens per request. Matched denotes Matched Vanilla.}
    \label{fig:query_latency}
\end{figure}

\textbf{Component ablations.} Full EvoLog has the highest F1 among the configurations in Fig.~\ref{fig:ablations}(a). Removing validity filtering produces the largest F1 decrease on HoH and Delete, whereas removing evolution context produces the largest decrease on Update and Restore. Each ablation removes one component while holding the remaining components and input length limit fixed. The HoH result agrees with the validity mechanism in Fig.~\ref{fig:mechanism}(a). Full EvoLog exceeds State-filtered Vanilla by only 0.21 F1 points on HoH but 6.30 on Restore. The Restore losses from removing expansion or context, together with Fig.~\ref{fig:mechanism}(b), link the gains to required-source coverage and evolution information. The context ablation keeps original-text identifiers, ordering, and content fixed; freed input space is not filled with additional sources.

\textbf{Evidence representation.} In Fig.~\ref{fig:ablations}(b), Original achieves 66.40 F1 on Restore, compared with 61.86 for Summary and 59.72 for Facts. The same ordering holds on HoH. These variants replace only the original passages with source summaries or extracted facts, holding the source set, source states, evolution context, and input length limit fixed. Compression savings are not used to add sources, so the comparison isolates evidence representation at fixed source coverage and evolution information. The results support retaining original-text evidence under the evaluated source sets and compression methods.

\subsection{Incremental Maintenance Efficiency}
\label{sec:maintenance_scalability}

\textbf{Comparison setup.} To quantify the maintenance overhead of recording source evolution, we compare EvoLog with State-filtered Vanilla and VersionRAG. The state-filtered baseline provides a reference for source-state maintenance alone, and VersionRAG serves as the version-aware baseline. All methods retain the same historical source texts and existing embeddings, execute Add, Replace, Delete, and Restore under the same operation semantics, and use their respective incremental maintenance procedures. Updates to derived structures and additional model calls required by VersionRAG are included in its maintenance cost.

\textbf{Scale settings.} $N$ denotes the total number of stored chunks, including historical versions, and $\Delta$ denotes the batch update size. For Add, $\Delta$ counts newly added chunks; for one-to-one Replace, it counts pairs of old and new chunks; for Delete and Restore, it counts chunks whose state changes. Restore only reactivates previously retained versions. All four operations are compared at $N=100{,}000$ and $\Delta=100$. The scaling experiments use Replace: we vary $N$ over 10,000, 50,000, and 100,000 with $\Delta$ fixed at 100, and vary $\Delta$ over 10, 50, 100, and 500 with $N$ fixed at 100,000. All methods process the same chunks, and we control the distributions of text length and history depth.

\begingroup
\makeatletter
\def\@dbflt#1{\@xdblfloat{#1}[t]}
\makeatother
\begin{table*}[pos=t]
\centering
\caption{Query cost and answer quality under identical caching rules. Costs are averaged over the request stream augmented with repetitions. Input length counts tokens sent to the final generator, with zero for cache hits. Restore DTA and Control F1 use the aggregation in Section~\ref{sec:experimental_setup}; repeated requests receive no additional weight.}
\label{tab:cache}
\small
\setlength{\tabcolsep}{4pt}
\renewcommand{\arraystretch}{1.15}
\begin{tabular*}{\textwidth}{@{\extracolsep{\fill}}ll*{5}{c}@{}}
\toprule
\multirow{2}{*}{Method} & \multirow{2}{*}{Cache} & \multicolumn{3}{c}{Cost over all requests} & \multicolumn{2}{c}{Quality on original instances} \\
\cmidrule(lr){3-5}\cmidrule(lr){6-7}
& & \makecell[c]{Hit rate\\(\%)} & \makecell[c]{Mean input length\\(tokens/request)} & \makecell[c]{Mean latency\\(s/request)} & \makecell[c]{Restore\\DTA (\%)} & \makecell[c]{Control\\F1} \\
\midrule
Matched Vanilla & Off & 0 & 3,060 & 2.790 & 36.7 & 28.70 \\
Matched Vanilla & On & 45 & 1,683 & 1.672 & 36.7 & 28.70 \\
\addlinespace[3pt]
EvoLog & Off & 0 & 2,960 & 2.830 & 51.8 & 28.88 \\
EvoLog & On & 45 & 1,628 & 1.712 & 51.8 & 28.88 \\
\bottomrule
\end{tabular*}
\end{table*}
\endgroup

\textbf{Timing protocol.} For each setting, we use 30 paired batches and report the median batch maintenance time. Each batch starts from its corresponding initial snapshot, and the methods are evaluated in an interleaved order; the GPU, encoder, encoding batch size, and persistence settings are held constant. We warm up the model before timing and avoid content-cache hits caused by repeated use of new text. Maintenance time is measured from update submission until all required writes are complete and the new state is queryable. It includes encoding, index updates, and maintenance of source states, logs, and any required derived structures, but excludes initial knowledge-base construction and answer generation.

\textbf{Maintenance cost.} At $N=100{,}000$ and $\Delta=100$, EvoLog takes 2.080 s for Add and 2.300 s for Replace, adding 0.160 s and 0.190 s over State-filtered Vanilla (SF); VersionRAG adds 3.760 s and 5.310 s (Fig.~\ref{fig:maintenance}). For Delete and Restore, EvoLog adds 0.056 s and 0.058 s over SF, versus 0.039 s and 0.082 s for VersionRAG. For Add and Replace, EvoLog reduces median maintenance time relative to VersionRAG by 63.4\% and 69.0\%, respectively. SF has the lowest median in every displayed setting, and EvoLog is slower than VersionRAG on Delete. EvoLog's operation-specific costs are consistent with the encoding rule in Eq.~\eqref{eq:incremental_encoding}. Add and Replace introduce new text that requires encoding, whereas Delete and Restore reuse retained passages and embeddings. The latter operations still incur source-state, log, and index maintenance, which is included in the reported times. This distinction connects original-text preservation with maintenance efficiency: changes in source applicability can be processed independently of content encoding.

\textbf{Scaling behavior.} At $\Delta=100$, increasing $N$ from 10,000 to 100,000 raises EvoLog's time from 2.120 to 2.300 s, an 8.5\% increase. EvoLog adds 0.160--0.190 s over SF, versus 4.690--5.310 s for VersionRAG. At $N=100{,}000$, increasing $\Delta$ from 10 to 500 raises EvoLog's time from 0.290 to 11.020 s; its added time over SF is 0.050--0.850 s, versus 0.680--25.630 s for VersionRAG. Across the tested Replace settings, EvoLog incurs less additional maintenance time over SF than VersionRAG. Total time varies more with update size than corpus size.

\begin{figure}[pos=!ht]
    \centering
    \includegraphics[width=\columnwidth]{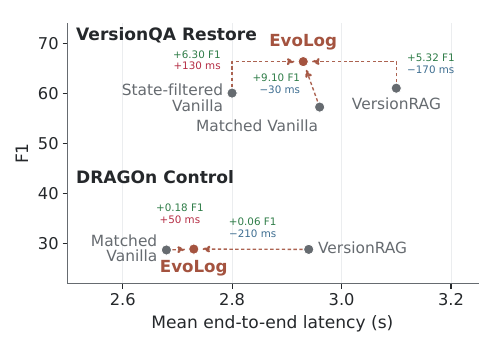}
    \caption{Answer F1 versus mean end-to-end latency with answer caching disabled. Dashed arrows compare EvoLog with each baseline for the same task. Labels report F1 and latency (ms) differences, calculated as EvoLog minus the baseline. Green indicates F1 gains; red and blue indicate latency increases and decreases, respectively.}
    \label{fig:quality_latency}
\end{figure}

\subsection{Online Query Efficiency and Answer Reuse}
\label{sec:query_stability}

\textbf{Online query efficiency.} We measure query latency on VersionQA Restore to assess the cost of evolution-aware evidence preparation and generation. In DRAGOn Control, the reference answers and required valid sources remain unchanged, providing a measure of overhead on queries unaffected by corpus updates. We compare Matched Vanilla, State-filtered Vanilla, VersionRAG, and EvoLog on Restore, and Matched Vanilla, VersionRAG, and EvoLog on Control. Answer caching is disabled for all methods. We use the same instances, evaluation checkpoints, models, input budgets, and output requirements as in the main experiments, and run all methods in the same serving environment at a request concurrency of one.

We decompose end-to-end latency into evidence preparation time and generation and response time, measured over two non-overlapping stages. Evidence preparation includes query encoding, retrieval, state processing, log access, loading the original text, reranking, and input assembly. Generation and response time spans the interval from submission of the complete generation request to receipt of the full answer. After warm-up with separate requests, we run the full evaluation stream five times, evaluating the methods in an interleaved order and restoring the initial state for each run. Fig.~\ref{fig:query_latency} reports mean stage durations, mean end-to-end latency, mean generation input tokens per request, and the 95th-percentile end-to-end latency (P95) for Matched Vanilla and EvoLog. P95 is computed from individual end-to-end request latencies.

Relative to Matched Vanilla on Restore, EvoLog adds 110 ms of preparation but reduces generation/response time by 140 ms, giving mean latency of 2.93 s versus 2.96 s (Fig.~\ref{fig:query_latency}). The corresponding P95 latencies are 3.83 s for EvoLog and 3.84 s for Matched Vanilla. Fig.~\ref{fig:quality_latency} shows a 6.30-point F1 gain over State-filtered Vanilla for 130 ms (4.6\%) additional latency. EvoLog also gains 9.10 F1 points over Matched Vanilla at similar latency and 5.32 F1 points over VersionRAG with 5.5\% lower latency. On Control, EvoLog scores 28.88 F1 versus Matched Vanilla's 28.70, with 50 ms (1.9\%) additional latency. Thus, EvoLog improves Restore quality beyond state filtering at modest online cost, with limited changes on unaffected queries.

\textbf{Answer reuse.} To quantify the cost savings from answer reuse, we apply identical exact-match request caching to Matched Vanilla and EvoLog and compare caching enabled and disabled. We retain the corpus operations and evaluation checkpoints of the original evaluation and insert repeated questions according to a fixed schedule that is independent of the method and answers. These additional requests account for 50\% of all requests. Each repeated request is annotated for the update stage at which it is issued. All four conditions use the same request sequence and are run five times, each run starting from the same corpus snapshot and an empty cache.

For each request, evidence is prepared from the corpus state at that request's checkpoint. A cached answer is reused only when the complete generation input, evidence-source versions and states, and generation configuration exactly match a cache entry. A cache hit skips the final generation call but retains evidence-preparation and cache-lookup costs. Table~\ref{tab:cache} reports costs over this augmented request stream, whereas Fig.~\ref{fig:query_latency} reports the original per-task streams. Cache hits contribute zero final-generation input tokens. Answer quality is computed on the original questions, sequences, and checkpoints using the aggregation in Section~\ref{sec:experimental_setup}; repeated requests receive no additional weight. Retrieval, reranking, and generation configurations are held fixed across conditions, with deterministic ranking and generation settings.

Cache-hit latencies are 0.280 s for Matched Vanilla and 0.320 s for EvoLog; the corresponding cache-miss latencies are 2.810 s and 2.850 s. Cache misses include 0.020 s of cache lookup overhead. Both methods achieve a cache hit rate of 45\%, and enabling caching reduces their mean generation input token counts by 45\%. Matched Vanilla's mean latency decreases from 2.790 s to 1.672 s, a reduction of 40.1\%; EvoLog's decreases from 2.830 s to 1.712 s, a reduction of 39.5\%. Restore DTA and Control F1 remain unchanged for both methods. Under the same caching rules, answer reuse therefore delivers comparable reductions in generation cost while preserving answer quality.

\subsection{Limitations and Future Work}
\label{sec:limitations}

EvoLog retrieves additional evidence by following source-version relationships recorded in evolution logs, but currently uses fixed limits on traversal depth and the number of expanded sources. This design keeps retrieval overhead under control, but may miss relevant evidence when version histories involve long revision chains or complex branching relationships. As a result, evidence coverage may be limited in more complex knowledge evolution scenarios.

Future work will explore adaptive log-guided retrieval strategies that dynamically adjust traversal depth and search scope based on query requirements and source-version relationships. Such strategies could prioritize version paths more likely to contain relevant evidence and terminate expansion once sufficient evidence has been collected. This would further improve evidence coverage in complex evolving corpora while preserving retrieval efficiency and source applicability constraints.
\section{Conclusion}
\label{sec:conclusion}

We presented EvoLog, a log-driven RAG framework for evolving corpora. By separating original content from changes in source states, EvoLog uses evolution logs to guide evidence retrieval and answer generation while preserving original passages as direct evidence. This design also enables incremental maintenance without full index rebuilding. Experiments on four dynamic RAG benchmarks show improved answer quality under stale-evidence interference and source deletion and restoration. The maintenance and latency measurements quantify the costs associated with these gains. The results support explicit tracking of source validity alongside semantic relevance in RAG over evolving corpora.

\bibliographystyle{elsarticle-num}
\bibliography{references}

\end{document}